\documentclass[journal,comsoc]{IEEEtran}

\usepackage[T1]{fontenc}% optional T1 font encoding
\usepackage{subcaption}
\usepackage{cite}
\usepackage{booktabs}
\usepackage[ruled,vlined]{algorithm2e}
\usepackage{amsmath}
\usepackage[protrusion=true,expansion=true]{microtype}
\usepackage{amssymb}
\usepackage{multirow}
\usepackage{tabularx}
\usepackage[table]{xcolor}
\usepackage{url}
\usepackage{colortbl}
\usepackage{exscale}
\usepackage{relsize}
\usepackage{siunitx}
\usepackage{array}
\usepackage{bm}
\usepackage{threeparttable}
\usepackage[final]{graphicx}

\definecolor{bestfill}{gray}{0.845}
\definecolor{secondfill}{gray}{0.944}
\definecolor{apsrow}{gray}{0.94}
\newcommand{\bestval}[1]{\cellcolor{bestfill}\textbf{#1}}
\newcommand{\secondval}[1]{\cellcolor{secondfill}\underline{#1}}

\makeatletter
\newcommand*\bigcdot{\mathpalette\bigcdot@{.5}}
\newcommand*\bigcdot@[2]{\mathbin{\vcenter{\hbox{\scalebox{#2}{$\m@th#1\bullet$}}}}}
\makeatother

\newtheorem{remark}{Remark}
\newtheorem{definition}{Definition}
\newtheorem{myTheo}{Theorem}

\newtheorem{myCorollary}{Corollary}

\begin{document}

\title{APSNet: Adaptive Priority Safety Network for Safety-Critical Control with Multiple Constraints}

\title{APSNet: Adaptive Priority Safety Network for Safety-Critical Control with Multiple Constraints}

\author{Zeyi~Liu, Changhao Hu, Songqiao~Hu, Wei~Xiao, Xiao~He, \IEEEmembership{Senior~Member,~IEEE}% <-this % stops a space
\thanks{This work was supported in part by National Natural Science Foundation of China under grants 62525308, 62473223, and 52172323, in part by Beijing Natural Science Foundation under grant L241016. (\emph{Corresponding author: Xiao He.})}

\thanks{Zeyi~Liu, Songqiao~Hu, Xiao~He are with the Department of Automation, and the Institute for Embodied Intelligence and Robotics, Tsinghua University, Beijing 100084, China (emails: liuzy21@tsinghua.org.cn, hsq23@mails.tsinghua.edu.cn, hexiao@tsinghua.edu.cn).}
\thanks{Changhao Hu is with the Zhejiang University-University of Illinois Urbana-Champaign Institute, Zhejiang University, Haining 314400, China.}
\thanks{Wei Xiao is with School of Electrical and Electronic Engineering,
Nanyang Technological University, Singapore, and with M3S, SMART
(e-mail: wei.xiao@ntu.edu.sg, weixy@mit.edu).}
}

\markboth{}{}

\maketitle

\begin{abstract}
In safety-critical control, several constraints with the same prescribed priority may differ in urgency as the system evolves. Although the order of projection onto fixed half-spaces does not affect their intersection, a later projection may violate a previously satisfied constraint. In this paper, an adaptive priority safety network (APSNet) is proposed to determine the projection order within each group while preserving the priority hierarchy among groups. Specifically, passive safety margins are predicted over constraint-dependent horizons under zero control input. Constraints with higher risk scores are projected later so that fewer subsequent projections can affect their satisfaction. An upper bound on the violation of each projected affine constraint after one pass is derived to quantify the effects of subsequent projections and input saturation separately. The gains of the high-order control barrier functions are calibrated offline through a differentiable projection layer and adjusted online within prescribed bounds. On held-out navigation maps, risk-based ordering improved the collision-free success rate over fixed ordering. Under risk-based ordering, adapting the gains at each step increased the proportion of episodes ending in collision-free arrival without lane or speed violations compared with fixed gains. Experiments on a robotic manipulator demonstrated object transport around static and moving obstacles.
\end{abstract}


\section{Introduction}

\IEEEPARstart{I}{ndustrial} inspection robots and intelligent vehicles often operate in environments where the constraints on their motion change as they approach surrounding objects~\cite{ojha2026dynamic,ojha2026locally,mu2024safe}. In addition to tracking a reference trajectory, a robot may need to avoid obstacles~\cite{basheer2026online,xu2025path,yang2026drl}, remain within its workspace, and maintain a prescribed distance from nearby operators while respecting velocity and actuator limits~\cite{xiong2025robust,ma2026safety,wang2025adaptive}. The control input required to satisfy one constraint may make it more difficult to satisfy another. In particular, even for obstacles assigned the same priority, the need for a control adjustment may vary considerably with their relative motion.

Control barrier functions (CBFs) provide a systematic way to characterize the control inputs that render a prescribed safe set forward invariant~\cite{ames2019control}. The nominal input can then be modified only when required by the barrier conditions~\cite{rauscher2016constrained}. For position and distance constraints, the control input may appear only after the constraint function has been differentiated several times along the system dynamics~\cite{nguyen2016exponential,cortez2019control,li2025embedded}. For constraints of higher relative degree, high-order control barrier functions (HOCBFs) yield an affine condition on the control input through a recursive construction~\cite{xiao2022high,wang2024highorder,peng2024adaptive}. The computational efficiency and interpretability of such conditions have facilitated their application to robot navigation~\cite{zhang2025robust,zhang2025neurodynamic,zhang2025meta}.

In practice, several barrier conditions often act on the same control input~\cite{li2024whole,bhatia2026decentralized,xiong2026multiple}. The corresponding quadratic program may become infeasible or overly restrictive~\cite{isaly2024feasibility,yang2025control,xie2025cbf,lee2023hierarchical}. In dense environments or under tight input limits, a fixed priority assignment may also fail to reflect changes in the urgency of individual constraints~\cite{iacono2026surgical,choi2025layered,maithani2025proactive}. Several extensions of CBF-based safety filters have been developed to reduce infeasibility and conservatism. For example, barrier conditions can be adapted to model uncertainties~\cite{yang2026overview,wei2026safety,shangguan2026critic} or evolving unsafe regions~\cite{hu2026evolving}. Optimal-decay and input-to-state safety formulations provide additional flexibility when the available control authority is limited~\cite{zeng2021safety,alan2023control}.

Online adaptation can help maintain predictive accuracy as operating conditions change~\cite{liu2026latency,liu2023realtime}. Safety filters have also been incorporated into policy learning~\cite{hu2025vlsa,wabersich2021predictive,xiao2025abnet}. CBF-based controllers have been combined with model-free reinforcement learning for safe exploration in continuous control tasks~\cite{cheng2019end}, and robust CBF layers have been employed in model-based reinforcement learning to account for model errors~\cite{emam2021safe}. In BarrierNet, HOCBF constraints are embedded in a differentiable quadratic programming layer, allowing the controller and the safety filter to be trained jointly~\cite{amos2017optnet,xiao2023barriernet}. Slack variables can be introduced to relax selected constraints. Alternatively, PoSafeNet represents constraint priorities by a partially ordered set and applies sequential projections consistent with the prescribed order~\cite{wong2026posafenet}. Hierarchical CBF methods prioritize safety tasks to reduce conflicts in physical human-robot interaction~\cite{maithani2025proactive}.

A priority hierarchy among groups alone leaves the projection order within each group unspecified. For example, a distant obstacle may approach the robot faster than a nearby one. In this case, the obstacle with the larger current clearance may have the smaller predicted safety margin. For a fixed set of half-spaces, changing the projection order leaves their intersection unchanged. However, the input obtained after a single pass depends in general on the order, since a later projection may violate an earlier constraint. Projecting a higher-risk constraint later limits the number of subsequent projections that can affect it. The HOCBF gains also affect the half-spaces onto which the nominal input is projected~\cite{xiao2022high,parwana2025rate}. Adjusting a shared gain may tighten one constraint while relaxing another.

To address both issues, an adaptive priority safety network (APSNet) is proposed in this paper. A differentiable safety layer filters the nominal input supplied by an external controller. At each sampling instant, APSNet determines the projection order from the predicted margins and adjusts the HOCBF gains for the resulting order using bounded projected-gradient updates. Specifically, future safety margins under zero input are used to compare the constraints before the nominal input is filtered. The order is held fixed during the gain updates at the current sampling instant, thereby avoiding the need to enumerate candidate orders or construct separate policy branches. Since a single pass does not guarantee joint constraint satisfaction or forward invariance, we also analyze the residual violation after projection.

The main contributions are summarized as follows.
\begin{enumerate}
    \item A dynamic ordering strategy is proposed for sequential half-space projections. The constraints within each group are ranked according to the safety margins predicted under zero control input, while the prescribed priority hierarchy among groups is preserved.
    \item An upper bound on the violation of each projected affine constraint is derived for a single pass. The bound separates the effects of later projections and input saturation. For the last constraint, the bound contains only the saturation term if the projection is performed.
    \item A bounded gain adaptation strategy is developed to rescale the HOCBF gains learned offline. At each control step, the update accounts for predicted safety margins, deviations from the nominal input, and departures from the offline gains.
\end{enumerate}

The remainder of this paper is organized as follows. Section~\ref{sec:preliminaries} reviews the barrier conditions and projection operators. Section~\ref{sec:problem_formulation} formulates the problem. Section~\ref{sec:the_proposed_scheme} presents APSNet and analyzes constraint violations after a single pass. Section~\ref{sec:experiments} reports the navigation and manipulation experiments. Section~\ref{sec:conclusion} concludes the paper.

\section{Preliminaries} \label{sec:preliminaries}

\subsection{Control Barrier Functions}
\label{subsec:preliminaries_cbf}

Consider a control-affine system of the form
\begin{equation}
    \dot{\mathbf{x}}=\mathbf{f}(\mathbf{x})+\mathbf{g}(\mathbf{x})\mathbf{u},
    \label{eq:pre_system}
\end{equation}
where $\mathbf{x}\in\mathbb{R}^n$ is the system state,
$\mathbf{f}:\mathbb{R}^n\rightarrow\mathbb{R}^n$ and
$\mathbf{g}:\mathbb{R}^n\rightarrow\mathbb{R}^{n\times m}$ are locally
Lipschitz continuous functions, and $\mathbf{u}\in U\subseteq
\mathbb{R}^m$ is the control input. The admissible set is
\begin{equation}
    U:=\{\mathbf{u}\in\mathbb{R}^m:-\mathbf{u}_{\min}\leq \mathbf{u}\leq \mathbf{u}_{\max}\},
    \label{eq:pre_input_set}
\end{equation}
where $\mathbf{u}_{\min},\mathbf{u}_{\max}\in\mathbb{R}_{\geq 0}^m$
bound each input component.

% Ames et al. (ECC 2019), Def. 1.
\begin{definition}[Forward invariance~\cite{ames2019control}]
A set $\mathcal{C}\subset\mathbb{R}^n$ is forward invariant for
system~\eqref{eq:pre_system} under a given feedback law if
$\mathbf{x}(t_0)\in\mathcal{C}$ implies $\mathbf{x}(t)\in\mathcal{C}$
for all $t\geq t_0$.
\end{definition}
% Ames et al. (ECC 2019), Def. 2 and Thm. 2 (regularity on the boundary).
\begin{definition}[Control barrier function~\cite{ames2019control}]
Let $B:\mathbb{R}^n\rightarrow\mathbb{R}$ be a continuously differentiable
function, and define the associated safe set, boundary, and interior as
\begin{equation}
    \begin{aligned}
        \mathcal{C}
        &:=
        \{\mathbf{x}\in\mathbb{R}^n:B(\mathbf{x})\geq0\},\\
        \partial\mathcal{C}
        &:=
        \{\mathbf{x}\in\mathbb{R}^n:B(\mathbf{x})=0\},\\
        \operatorname{Int}(\mathcal{C})
        &:=
        \{\mathbf{x}\in\mathbb{R}^n:B(\mathbf{x})>0\}.
    \end{aligned}
    \label{eq:pre_cbf_set}
\end{equation}

The function $B(\mathbf{x})$ is a CBF for system~\eqref{eq:pre_system}
if $\nabla B(\mathbf{x})\neq0$ for all $\mathbf{x}\in\partial\mathcal{C}$
and there exists an extended class-$K$ function $\alpha$ such that
for every $\mathbf{x}\in\mathcal{C}$, at least one $\mathbf{u}\in U$
satisfies
\begin{equation}
    L_fB(\mathbf{x})+L_gB(\mathbf{x})\mathbf{u}+\alpha(B(\mathbf{x}))\geq0,
    \label{eq:pre_cbf_condition}
\end{equation}
where $L_fB(\mathbf{x}):=\nabla B(\mathbf{x})^\top\mathbf{f}(\mathbf{x})$
and $L_gB(\mathbf{x}):=\nabla B(\mathbf{x})^\top\mathbf{g}(\mathbf{x})$
denote the Lie derivatives along $\mathbf{f}$ and $\mathbf{g}$, respectively.
\end{definition}

A locally Lipschitz controller $\mathbf{u}(t)$ satisfying
\eqref{eq:pre_cbf_condition} renders $\mathcal{C}$ forward invariant
for system~\eqref{eq:pre_system}~\cite{ames2017control}. When
$L_gB(\mathbf{x})$ vanishes, the input cannot affect the first
derivative of $B$ at $\mathbf{x}$. For constraints of higher
relative degree, the input appears only after further differentiation.

\subsection{High-Order Control Barrier Functions}
\label{subsec:preliminaries_hocbf}

% Xiao and Belta (TAC 2022), Def. 6.
\begin{definition}[Relative degree~\cite{xiao2022high}]
The relative degree of a sufficiently differentiable function
$B:\mathbb{R}^n\rightarrow\mathbb{R}$ with respect to
system~\eqref{eq:pre_system} is the number of differentiations of
$B(\mathbf{x})$ along the dynamics needed for $\mathbf{u}$ to appear explicitly.
\end{definition}

% Xiao and Belta (TAC 2022), Def. 8 and Remark 2, time-invariant case.
\begin{definition}[High-order control barrier function~\cite{xiao2022high}]
For a constraint $B(\mathbf{x})\geq0$ with $B\in C^r$ and relative degree $r$, define $\psi_i(\mathbf{x})$ for $1\leq i<r$ and
$\psi_r(\mathbf{x},\mathbf{u})$ recursively by
\begin{equation}
    \psi_i:=\dot{\psi}_{i-1}(\mathbf{x})+\alpha_i(\psi_{i-1}(\mathbf{x})),
    \label{eq:pre_hocbf_recursion}
\end{equation}
where $i=1,\ldots,r$, $\alpha_i(\cdot)$ is a sufficiently smooth class-${K}$ function and
$\psi_0(\mathbf{x})=B(\mathbf{x})$. The associated sets are
\begin{equation}
    \mathcal{C}_i:=\{\mathbf{x}\in\mathbb{R}^n:\psi_{i-1}(\mathbf{x})\geq0\},
    \quad i=1,2,\cdots,r .
    \label{eq:pre_hocbf_sets}
\end{equation}

The function $B(\mathbf{x})$ is an HOCBF of relative degree $r$ for
system~\eqref{eq:pre_system} if there exist class-$K$ functions
$\alpha_1,\ldots,\alpha_r$ such that, for all
$\mathbf{x}\in\bigcap_{i=1}^r\mathcal{C}_i$,
\begin{equation}
    \begin{aligned}
    &\sup_{\mathbf{u}\in U}
    \Big[L_f^rB(\mathbf{x})+L_gL_f^{r-1}B(\mathbf{x})\mathbf{u}\\
    &\qquad {}+\mathcal{O}(B(\mathbf{x}))
        +\alpha_r(\psi_{r-1}(\mathbf{x}))\Big]\geq0,
    \end{aligned}
    \label{eq:pre_hocbf_condition}
\end{equation}
where $L_f^r$ denotes the $r$th Lie derivative along $\mathbf{f}$
and $\mathcal{O}(B(\mathbf{x}))$ collects terms involving derivatives
of $B(\mathbf{x})$ up to order $r-1$.
\end{definition}

Given a reference input $\mathbf{u}_{\rm ref}$, the safety filter
seeks an admissible input that satisfies the HOCBF condition while
minimizing the deviation from $\mathbf{u}_{\rm ref}$. The resulting
optimization problem is formulated as
\begin{equation}
    \begin{aligned}
    \mathbf{u}^*&=\arg\min_{\mathbf{u}\in U}
        \|\mathbf{u}-\mathbf{u}_{\rm ref}\|^p\\
    \text{s.t.}\quad
    &L_f^rB(\mathbf{x})+L_gL_f^{r-1}B(\mathbf{x})\mathbf{u}\\
    &\quad {}+\mathcal{O}(B(\mathbf{x}))
        +\alpha_r(\psi_{r-1}(\mathbf{x}))\geq0,
    \end{aligned}
    \label{eq:pre_safety_filter}
\end{equation}
where $p$ denotes the exponent of the norm in the objective.
For $r=1$, the inequality in \eqref{eq:pre_safety_filter} reduces to
the CBF condition in \eqref{eq:pre_cbf_condition}. In general, if a
locally Lipschitz feedback controller continuously satisfies the
inequality in \eqref{eq:pre_safety_filter}, the set
$\bigcap_{i=1}^r\mathcal{C}_i$ is forward invariant for
system~\eqref{eq:pre_system}~\cite{xiao2022high}.

\subsection{Half-Space Projection in the Safety Layer}
\label{subsec:preliminaries_halfspace_projection}

Let $S=\{1,\ldots,N\}$ index the safety constraints
$b_q(\mathbf{x})\geq0$. For a given state $\mathbf{x}$, the CBF
or HOCBF condition for constraint $q\in S$ is affine in the
control input and can be written as
\begin{equation}
    \mathbf{A}_q(\mathbf{x})\mathbf{u}\geq c_q(\mathbf{x}),
    \label{eq:pre_halfspace}
\end{equation}
where $\mathbf{A}_q(\mathbf{x})\in\mathbb{R}^{1\times m}$ and
$c_q(\mathbf{x})\in\mathbb{R}$. The corresponding feasible half-space is
\begin{equation}
    H_q(\mathbf{x}):=\{\mathbf{u}\in\mathbb{R}^m:\mathbf{A}_q(\mathbf{x})\mathbf{u}\geq c_q(\mathbf{x})\}.
    \label{eq:pre_feasible_halfspace}
\end{equation}

For $\mathbf{A}_q(\mathbf{x})\ne\mathbf{0}$, the Euclidean projection onto $H_q(\mathbf{x})$ is
\begin{equation}
    \Pi_q(\mathbf{u})=\arg\min_{\mathbf{v}\in\mathbb{R}^m}\|\mathbf{v}-\mathbf{u}\|^2
    \quad {\rm s.t.}\quad \mathbf{A}_q(\mathbf{x})\mathbf{v}\geq c_q(\mathbf{x}),
    \label{eq:pre_projection_program}
\end{equation}
which admits the closed-form solution~\cite{bauschke1996projection}
\begin{equation}
    \Pi_q(\mathbf{u})=\mathbf{u}+
    \frac{\operatorname{ReLU}\big(c_q(\mathbf{x})-\mathbf{A}_q(\mathbf{x})\mathbf{u}\big)}
    {\|\mathbf{A}_q(\mathbf{x})\|^2}
    \mathbf{A}_q(\mathbf{x})^\top .
    \label{eq:pre_projection_closed}
\end{equation}

\subsection{Ellipsoidal Control Barrier Function Construction}
\label{subsec:preliminaries_cbf_construction}

To account for the dimensions of the system and the obstacles,
we adopt the ellipsoidal separation method in~\cite{funada2025ellipsoidal}.
Each convex footprint is enclosed in its minimum-volume enclosing
ellipsoid (MVEE). Let $\mathcal{E}_0$ denote the system ellipsoid
and $\mathcal{E}_j$ the ellipsoid of obstacle
$j\in\{1,\ldots,N_{\mathrm{obs}}\}$. For a center $\mathbf{p}_k$
and a shape matrix $\bar{\mathbf{Q}}_k$, the $k$th ellipsoid is
given by
\begin{equation}
    \mathcal{E}_k
    =
    \left\{
        \mathbf{q}\in\mathbb{R}^{d}
        :
        (\mathbf{q}-\mathbf{p}_k)^\top
\bar{\mathbf{Q}}_k^{-\top}\bar{\mathbf{Q}}_k^{-1}
(\mathbf{q}-\mathbf{p}_k)
\leq 1    \right\},
    \label{eq:method_mvee_set}
\end{equation}
where $\mathbf{q}\in\mathbb{R}^d$, $\mathbf{p}_k\in\mathbb{R}^d$,
and $\bar{\mathbf{Q}}_k=\mathbf{R}_k\mathbf{Q}_k\mathbf{R}_k^\top$.
Here, $\mathbf{R}_k$ is a rotation matrix, and
$\mathbf{Q}_k=\operatorname{diag}(a_{k,1},\ldots,a_{k,d})$ contains
the positive semi-axis lengths. For brevity, the dependence of
$\mathbf{p}_0$ and $\bar{\mathbf{Q}}_0$ on the system state
$\mathbf{x}$ is omitted.

For each obstacle $\mathcal{E}_j$, a unit vector
$\mathbf{z}_{0j}\in\mathbb{R}^d$ defines a point of tangency on $\mathcal{E}_0$
\begin{equation}
    \mathbf{m}_{0j}=\mathbf{p}_0+\bar{\mathbf{Q}}_0 \mathbf{z}_{0j},
    \label{eq:method_support_point}
\end{equation}
which determines the supporting hyperplane of $\mathcal{E}_0$
at $\mathbf{m}_{0j}$. The candidate separating hyperplane for $(\mathcal{E}_0,\mathcal{E}_j)$ is
\begin{equation}
    l_{0j}
    =
    \left\{
        \mathbf{q}\in\mathbb{R}^{d}
        :
        \mathbf{z}_{0j}^{\top}\bar{\mathbf{Q}}_0^{-1}\mathbf{q}
        -1
        -\mathbf{z}_{0j}^{\top}\bar{\mathbf{Q}}_0^{-1}\mathbf{p}_0
        =
        0
    \right\},
    \label{eq:method_support_hyperplane}
\end{equation}
where $\bar{\mathbf{Q}}_0^{-1}\mathbf{z}_{0j}$ is an outward
normal to $l_{0j}$. The signed separation from $l_{0j}$ to
$\mathcal{E}_j$ is then obtained as
\begin{equation}
    h_{0j}(\mathbf{x},\mathbf{z}_{0j})
    =
    \frac{
    -\|\bar{\mathbf{Q}}_j\bar{\mathbf{Q}}_0^{-1}\mathbf{z}_{0j}\|_2
    +(\mathbf{p}_j-\mathbf{p}_0)^{\top}\bar{\mathbf{Q}}_0^{-1}\mathbf{z}_{0j}
    -1
    }
    {\|\bar{\mathbf{Q}}_0^{-1}\mathbf{z}_{0j}\|_2}.
    \label{eq:pre_funada_ellipsoid_distance}
\end{equation}

A positive $h_{0j}(\mathbf{x},\mathbf{z}_{0j})$ indicates
that $l_{0j}$ separates the two ellipsoids. The physical footprints are therefore collision-free if enclosed by the respective ellipsoids at the evaluated poses. For disjoint ellipsoids, maximizing
$h_{0j}(\mathbf{x},\mathbf{z}_{0j})$ over $\|\mathbf{z}_{0j}\|_2=1$
yields their Euclidean distance~\cite{funada2025ellipsoidal}.

\begin{figure*}[!htbp]
    \centering
    \includegraphics[width=0.86\textwidth]{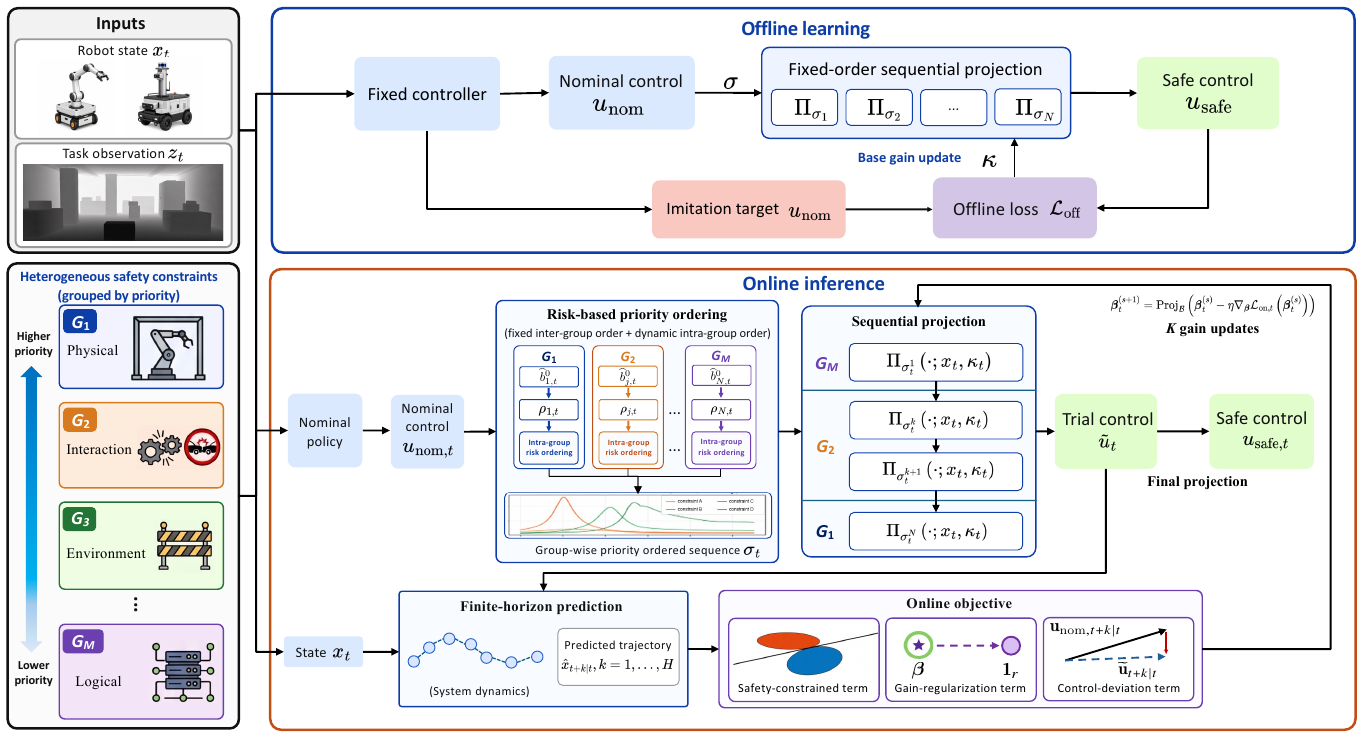}
    \caption{APSNet framework. Online projections follow increasing group priority and, within each group, increasing risk.}
    \label{fig:apsnet_framework}
\end{figure*}

\section{Problem Formulation}\label{sec:problem_formulation}

At each sampling instant $t$, an external reference controller
provides a nominal input $\mathbf{u}_{{\rm nom},t}$ for
system~\eqref{eq:pre_system}. The nominal input may conflict with one or more of the $N$ safety constraints
\begin{equation}
    b_q(\mathbf{x})\geq 0,
    \label{eq:method_multiple_constraints}
\end{equation}
where $q\in S:=\{1,\ldots,N\}$. For time-varying constraints,
the sampling index is omitted when the sampling instant is fixed.
The individual and overall safe sets are defined as
\begin{align}
    \mathcal{C}_q&:=\{\mathbf{x}\in\mathbb{R}^n:b_q(\mathbf{x})\geq0\},\\
    \mathcal{C}&:=\bigcap_{q=1}^{N}\mathcal{C}_q.
\end{align}

For the HOCBF recursion, we adopt linear class-$K$ functions
$\alpha_\ell(s)=\kappa_\ell s$ with $\kappa_\ell>0$. Let $r_q$
denote the number of gains used for constraint $q$ and
$r:=\max_q r_q$. The gains are collected in
$\boldsymbol{\kappa}:=[\kappa_1,\ldots,\kappa_r]^\top$.
At each sampling instant, an affine constraint is obtained either
from the CBF or HOCBF condition or from the local prediction model
in Section~\ref{subsec:offline_gain_learning}. In both cases,
the constraint takes the form
\begin{equation}
    \mathbf{A}_q(\mathbf{x})\mathbf{u}
    \geq {c}_q(\mathbf{x};\boldsymbol{\kappa}),
    \label{eq:method_affine_hocbf}
\end{equation}
where the dependence of $\mathbf{A}_q$ on the gains is omitted
for brevity. For a CBF or HOCBF, $r_q$ equals the relative degree.
The local prediction model uses two gains without assuming a
relative degree of two. Constraint $q$ uses the first $r_q$
entries of $\boldsymbol{\kappa}$, so a shared gain can tighten one constraint and relax another.

The index set $S$ is partitioned into $M$ functional groups
$\mathcal{G}_1\succ\mathcal{G}_2\succ\cdots\succ\mathcal{G}_M$,
ranked from highest to lowest priority according to the
consequences of constraint violation. The groups are processed
from $\mathcal{G}_M$ to $\mathcal{G}_1$, leaving fewer subsequent
projections for constraints in higher-priority groups. Only the
order within each group can change online. The objective is
to determine the projection order within each group at each
sampling instant while preserving the prescribed hierarchy and
limiting the deviation from the nominal input. In APSNet, the
order is determined by the state-dependent risks of the
constraints. The gains are calibrated offline and then adjusted online by a fixed number of projected-gradient steps.

\section{Adaptive Priority Safety Network} \label{sec:the_proposed_scheme}

As illustrated in Fig.~\ref{fig:apsnet_framework}, the base HOCBF gains
are learned offline with a fixed projection order. At each sampling instant, APSNet reorders constraints within each group by predicted risk. The resulting
order is retained throughout the gain updates and the final projection
pass.

\subsection{Offline Gain Learning}
\label{subsec:offline_gain_learning}

An external controller supplies the nominal input
\begin{equation}
    \mathbf{u}_{\rm nom}
    =
    \pi_{\rm ref}(\mathbf{x},\mathbf{z}),
    \label{eq:method_nominal_control}
\end{equation}
where $\pi_{\rm ref}$ denotes the reference policy and $\mathbf{z}$
contains additional observations or task information. A permutation
$\sigma=(\sigma_1,\sigma_2,\cdots,\sigma_N)$ of the $N$ constraints
is sampled once at random and held fixed throughout training. Starting from $\mathbf{u}^{(0)}=\mathbf{u}_{\rm nom}$,
we project the nominal input successively onto the corresponding
half-spaces in the sampled order,
\begin{equation}
    \mathbf{u}^{(k)}
    =
    \Pi_{{\sigma}_k}
    \left(
        \mathbf{u}^{(k-1)}
    \right),
    \label{eq:method_offline_projection}
\end{equation}
where $k=1,\ldots,N$ and $\Pi_{\sigma_k}$ is given by
\eqref{eq:pre_projection_closed}. The input bounds are imposed
only after the last projection, yielding
$\mathbf{u}_{\rm safe}=\operatorname{Proj}_U(\mathbf{u}^{(N)})$,
where $\operatorname{Proj}_U$ denotes componentwise clipping to
the bounds in \eqref{eq:pre_input_set}. In the differentiable layer,
the denominator in \eqref{eq:pre_projection_closed} is replaced by
$\max\{\|\mathbf A_q\|_2^2,\tau\}$ with $\tau=10^{-8}$.

For finite-size objects, the half-spaces are constructed from
the signed separation between the corresponding MVEEs. Consider
the system ellipsoid $\mathcal{E}_0$ and the obstacle ellipsoid
$\mathcal{E}_j$ in \eqref{eq:method_mvee_set}. During offline
learning, the support direction $\bar{\mathbf{z}}_{0j}$ is initialized
along the line joining their centers.
The pairwise safety function is defined as
\begin{equation}
    b_{0j}(\mathbf{x})
    :=
    h_{0j}(\mathbf{x},\bar{\mathbf{z}}_{0j}),
    \label{eq:method_mvee_cbf}
\end{equation}
where $h_{0j}(\cdot,\cdot)$ denotes the signed ellipsoidal separation
in \eqref{eq:pre_funada_ellipsoid_distance}. The support direction
$\bar{\mathbf{z}}_{0j}$ is held fixed when taking derivatives with
respect to $\mathbf{x}$ and is omitted from the arguments of
$b_{0j}$ for brevity. Each pairwise constraint $b_{0j}$ is included
in $\{b_q\}_{q=1}^{N}$.

For the unicycle in \eqref{eq:exp_unicycle_dynamics}, a fixed
support direction gives
$L_g b_{0j}=(\partial b_{0j}/\partial\theta,0)$. As the system
ellipsoid rotates with the heading, $\partial b_{0j}/\partial\theta$
need not vanish. A uniform relative degree of two therefore cannot
be assumed. To obtain an affine constraint in the control input,
we use a local discrete-time prediction inspired by the HOCBF
recursion. Let $F_{\Delta t}$ denote the one-step state-transition
map over a sampling interval $\Delta t$. For a given support
direction, $b_{q,t+k}$ is evaluated at the predicted obstacle
pose and the corresponding robot pose at step $t+k$. For
$s=t,t+1$, we define
\begin{equation}
    \phi_{q,s}(\mathbf{x}) =
    \frac{b_{q,s+1}(F_{\Delta t}(\mathbf{x},\mathbf{0}))
    -b_{q,s}(\mathbf{x})}{\Delta t}
    +\kappa_1 b_{q,s}(\mathbf{x}),
    \label{eq:method_mvee_phi}
\end{equation}
where the first term measures the change in the safety margin per
unit time under zero input. With the gains and support direction
held fixed over both steps, the residual is given by
\begin{equation}
    \mathcal R_{q,t}(\mathbf{u}) = \frac{\phi_{q,t+1}(F_{\Delta t}(\mathbf{x}_t,\mathbf{u})) -\phi_{q,t}(\mathbf{x}_t)}{\Delta t} +\kappa_2\phi_{q,t}(\mathbf{x}_t).
    \label{eq:method_mvee_residual}
\end{equation}

To apply the projection in \eqref{eq:method_offline_projection},
we approximate the condition $\mathcal R_{q,t}(\mathbf u)\geq0$
locally about the zero input. The coefficients in
\eqref{eq:method_affine_hocbf} are obtained by forward differences as
\begin{equation}
    {\left[\mathbf A_{q,t}\right]_\ell} = \frac{\mathcal R_{q,t}(\delta\mathbf e_\ell) -\mathcal R_{q,t}(\mathbf 0)}{\delta},\quad c_{q,t} = -\mathcal R_{q,t}(\mathbf 0),
    \label{eq:method_mvee_halfspace_terms}
\end{equation}
where $\mathbf e_\ell$ is the $\ell$-th coordinate vector and
$\delta>0$ is the perturbation size. If $\mathcal R_{q,t}$ is
differentiable at $\mathbf 0$, $\mathbf A_{q,t}$ converges to
$\nabla_{\mathbf u}\mathcal R_{q,t}(\mathbf 0)^\top$ as
$\delta\to0^+$. Only the resulting local half-space is used
in the projection.

The projection operators are differentiable almost everywhere,
allowing the base gains $\boldsymbol{\kappa}$ to be optimized
through the safety layer. Since a subsequent projection may
violate a previously satisfied constraint, the offline objective
penalizes both deviations from the nominal input and residual
violations of the affine constraints after clipping. The base
gains are learned by solving
\begin{equation}
\begin{aligned}
    \min_{\boldsymbol{\kappa}>\mathbf{0}}
    \mathcal{L}_{\rm off}
    &=
    \mathbb{E}_{(\mathbf{x},\mathbf{z})}
    \Bigg[
        \left\|
            \mathbf{u}_{\rm safe}(\mathbf{x},\mathbf{z};{\boldsymbol{\kappa}})
            -\mathbf{u}_{\rm nom}
        \right\|_2^2
    \\
    &\;{}
    +
    \lambda_s
    \sum_{q=1}^{N}
        \left[
            c_q(\mathbf{x};{\boldsymbol{\kappa}})
            -
            \mathbf{A}_q(\mathbf{x})\,
            \mathbf{u}_{\rm safe}(\mathbf{x},\mathbf{z};{\boldsymbol{\kappa}})
        \right]^2_{+}
    \Bigg],
    \label{eq:method_offline_objective}
\end{aligned}
\end{equation}
where $\mathbf{u}_{\rm nom}$ is given by
\eqref{eq:method_nominal_control} and $\lambda_s>0$ weights the
safety penalty. Online updates rescale the learned gains $\boldsymbol{\kappa}$.

\subsection{Online Inference}
\label{subsec:online_inference}

At sampling instant $t$, the nominal input is given by
\begin{equation}
    \mathbf{u}_{{\rm nom},t}
    =
    \pi_{\rm ref}(\mathbf{x}_t,\mathbf{z}_t),
    \label{eq:method_online_nominal_control}
\end{equation}
where $\mathbf{x}_t$ and $\mathbf{z}_t$ are the current state and
task observation, respectively. The group priorities specified in
Section~\ref{sec:problem_formulation} are preserved. Within each
group, a constraint with a larger current margin may have a smaller
margin at a future instant. Hence, we propagate the dynamics for
$P_q$ steps under zero input and calculate the passive safety margin
for constraint $q$ as
\begin{equation}
    \widehat{b}_{q,t}^{0}
    =
    b_{q,t+P_q}\left(
        F_{\Delta t}^{(P_q)}(\mathbf{x}_t;\mathbf{0})
    \right),
    \label{eq:method_passive_margin}
\end{equation}
where $F_{\Delta t}^{(P_q)}$ denotes $P_q$ successive applications
of $F_{\Delta t}$ with zero input. In the navigation task, we set
$P_q=1$ for the speed constraint and $P_q=2$ for the lane and
obstacle constraints. The corresponding risk score is defined as
\begin{equation}
    \rho_{q,t}
    =
    \frac{1}{\varepsilon_\rho + [\widehat{b}_{q,t}^{0}]_+},
    \label{eq:method_online_risk}
\end{equation}
where $[a]_+ := \max\{a,0\}$ and $\varepsilon_\rho>0$ ($0.08$ in
the navigation task). As a positive margin decreases, the risk
score increases. All nonpositive margins yield the same maximum
score of $1/\varepsilon_\rho$. APSNet obtains the projection order
$\sigma_t=(\sigma_t^1,\ldots,\sigma_t^N)$ by sorting the constraints
within each group in ascending order of risk. Constraints with
equal scores retain their original relative order within the group.

For the resulting order $\sigma_t$, APSNet adjusts the base gains
$\boldsymbol{\kappa}$ using a scaling vector
$\boldsymbol{\beta}_t=[\beta_{1,t},\beta_{2,t},\cdots,\beta_{r,t}]^\top$.
The online gains are given by
$\boldsymbol{\kappa}_t=\boldsymbol{\kappa}\odot\boldsymbol{\beta}_t$,
where $\odot$ denotes element-wise multiplication.
We restrict the scaling vector to
\begin{equation}
    \mathcal{B}
    =
    \left\{
    \boldsymbol{\beta}\in\mathbb{R}^{r}
    \,\middle|\,
    \beta_{\min}
    \leq
    \beta_{\ell}
    \leq
    \beta_{\max}
    \right\},
    \label{eq:method_online_beta_set}
\end{equation}
where the inequalities hold for each $\ell=1,\ldots,r$ and the bounds satisfy
$0<\beta_{\min}<1<\beta_{\max}$. Hence, the online gains remain
positive and bounded, and $\boldsymbol{\beta}=\mathbf{1}_r$ recovers
the base gains. In particular, $\alpha_{\ell,t}(s)=\kappa_{\ell,t}s$
remains an extended class-$K$ function at each sampling instant.

For each MVEE-based constraint $(0,j)$, the support direction
is updated before evaluating \eqref{eq:method_mvee_cbf}.
One iteration on the unit sphere is given by
\begin{align}
    \mathbf{z}_{0j,t}
    &=
    \frac{
        \mathbf{z}_{0j,t-1}
        +
        \gamma_z \mathbf{d}_{0j,t}
    }
    {
    \left\|
        \mathbf{z}_{0j,t-1}
        +
        \gamma_z \mathbf{d}_{0j,t}
    \right\|_2
    }\label{eq:method_support_iterate},\\
    \mathbf{d}_{0j,t}
    &=
    \left(
        \mathbf{I}
        -
        \mathbf{z}_{0j,t-1}\mathbf{z}_{0j,t-1}^{\top}
    \right)
    \nabla_{\mathbf{z}} h_{0j}(\mathbf{x}_t,\mathbf{z}_{0j,t-1}),
    \label{eq:method_online_support_update}
\end{align}
where $\gamma_z>0$ is the step size. The update in
\eqref{eq:method_online_support_update} projects the gradient of
the signed separation onto the tangent space of the unit sphere.
The support direction remains fixed in
\eqref{eq:method_mvee_phi}--\eqref{eq:method_mvee_halfspace_terms}.

During online inference, the input bounds are enforced after
each projection. Starting from the nominal input
$\widetilde{\mathbf{u}}_t^{(0)}=\mathbf{u}_{{\rm nom},t}$, we compute
the trial input at stage $k$ as
\begin{equation}
    \mathbf v_t^{(k)} = \Pi_{\sigma_t^k}\big(\widetilde{\mathbf u}_t^{(k-1)}; \mathbf x_t,\boldsymbol\kappa_t\big),\quad \widetilde{\mathbf u}_t^{(k)} = \operatorname{Proj}_U\big(\mathbf v_t^{(k)}\big),
    \label{eq:method_online_projection}
\end{equation}
where $\mathbf v_t^{(k)}$ denotes the input before clipping.
During gain adaptation, the denominator of the projection is
regularized as in offline learning. For the final input, APSNet skips the projection if
$\|\mathbf A_{\sigma_t^k}\|_2^2<\tau$. In this case,
$\mathbf v_t^{(k)}=\widetilde{\mathbf u}_t^{(k-1)}$.

For each candidate $\boldsymbol{\beta}$, we initialize
$\widehat{\mathbf{x}}_{t|t}=\mathbf{x}_t$ and predict the next $H$
states using the transition map in \eqref{eq:method_passive_margin},
\begin{equation}
    \widehat{\mathbf{x}}_{t+k+1|t}
    =
    F_{\Delta t}\big(
        \widehat{\mathbf{x}}_{t+k|t},
        \widetilde{\mathbf{u}}_{t+k|t}
    \big),
    \label{eq:method_online_prediction}
\end{equation}
where $k=0,\ldots,H-1$. At each predicted state
$\widehat{\mathbf{x}}_{t+k|t}$, the nominal input
$\mathbf{u}_{{\rm nom},t+k|t}$ is filtered by
\eqref{eq:method_online_projection} with the order $\sigma_t$
and gains $\boldsymbol{\kappa}\odot\boldsymbol{\beta}$.
Both the filtered input $\widetilde{\mathbf{u}}_{t+k|t}$ and
the next predicted state therefore depend on $\boldsymbol{\beta}$.
The objective for online gain adaptation is given by
\begin{equation}
\begin{aligned}
    \mathcal{L}_{{\rm on},t}
    =&\;
    \lambda_b
    \sum_{k=1}^{H}
    \sum_{q=1}^{N}
        \left[
            \varepsilon_b
            -
            b_{q,t+k}\left(\widehat{\mathbf{x}}_{t+k|t}\right)
        \right]_{+}^{2}
    \\
    &+
    \lambda_u
    \sum_{k=0}^{H-1}
        \left\|
            \widetilde{\mathbf{u}}_{t+k|t}
            -
            \mathbf{u}_{{\rm nom},t+k|t}
        \right\|_2^2 +
    \lambda_{\beta}
    \left\|
        \boldsymbol{\beta}
        -
        \mathbf{1}_r
    \right\|_2^2,
    \label{eq:method_online_objective}
\end{aligned}
\end{equation}
where $\varepsilon_b\geq0$ denotes the desired safety buffer.
The first term penalizes predicted margins below the buffer,
and the second penalizes deviations from the nominal input.
The third term regularizes $\boldsymbol{\beta}$ around $\mathbf{1}_r$
to limit departures from the base gains. $\lambda_b$, $\lambda_u$, and $\lambda_{\beta}$ weight the
three terms, respectively.

At each sampling instant, the scaling vector is initialized with
the value obtained at the preceding instant, i.e.,
$\boldsymbol{\beta}_t^{(0)}=\boldsymbol{\beta}_{t-1}$.
With the projection order fixed, APSNet performs $K$ projected-gradient updates of the form
\begin{equation}
    \boldsymbol{\beta}_t^{(s+1)}
    =
    \operatorname{Proj}_{\mathcal{B}}
    \left(
        \boldsymbol{\beta}_t^{(s)}
        -
        \eta
        \nabla_{\boldsymbol{\beta}}
        \mathcal{L}_{{\rm on},t}
        \left(
            \boldsymbol{\beta}_t^{(s)}
        \right)
    \right),
    \label{eq:method_online_update}
\end{equation}
where $s=0,1,\ldots,K-1$, $\eta>0$ is the learning rate, and
$\operatorname{Proj}_{\mathcal{B}}$ denotes the Euclidean
projection onto $\mathcal{B}$. The horizon $H$ is chosen to
capture short-term changes in the margins while limiting
prediction error. The computational budget per sample determines
the number of updates $K$. With
$\boldsymbol{\beta}_t=\boldsymbol{\beta}_t^{(K)}$, the online gains
are obtained by element-wise scaling. The projections are then
recomputed with the updated gains, yielding the control input
applied to the plant,
\begin{equation}
    \mathbf{u}_{{\rm safe},t}
    =
    \widetilde{\mathbf{u}}_t^{(N)},
    \label{eq:method_online_final_control}
\end{equation}
where $\widetilde{\mathbf{u}}_t^{(N)}$ is obtained from
\eqref{eq:method_online_projection}. As summarized in
Algorithm~\ref{alg:apsnet_online}, the order is computed once and
reused for all $K$ updates over the $H$-step horizon and for the
final projection pass. For fixed model dimensions, bounded $P_q$,
and a fixed number of support updates, the computational cost per
sample is $O(N\log N+(KH+1)N)$.

\begin{algorithm}[!htbp]
\DontPrintSemicolon
\caption{Online Inference in APSNet}
\label{alg:apsnet_online}
\KwIn{
Current state $\mathbf{x}_t$, task observation $\mathbf{z}_t$, external reference controller
$\pi_{\rm ref}$, base gains $\boldsymbol{\kappa}$, previous
gain-scaling vector $\boldsymbol{\beta}_{t-1}$, previous support directions
$\{\mathbf{z}_{0j,t-1}\}$, ordered constraint groups
$\{\mathcal{G}_m\}_{m=1}^{M}$, input set $U$, prediction lengths
$\{P_q\}_{q=1}^N$, prediction horizon $H$, and update count $K$
}
\KwOut{
Filtered control input $\mathbf{u}_{{\rm safe},t}$, updated gain-scaling vector
$\boldsymbol{\beta}_t$, and updated support directions $\{\mathbf{z}_{0j,t}\}$
}
Compute the nominal input $\mathbf{u}_{{\rm nom},t}$ via
\eqref{eq:method_online_nominal_control}\;
\ForEach{MVEE-based constraint $(0,j)$}{
Update the support direction $\mathbf{z}_{0j,t}$ via
\eqref{eq:method_support_iterate}--\eqref{eq:method_online_support_update}\;
Evaluate $b_{0j}(\mathbf{x}_t)=h_{0j}(\mathbf{x}_t,\mathbf{z}_{0j,t})$\;
}
\ForEach{constraint $q\in\{1,2,\cdots,N\}$}{
Compute the passive safety margin $\widehat{b}_{q,t}^{0}$ via
\eqref{eq:method_passive_margin}\;
Compute the risk score $\rho_{q,t}$ via
\eqref{eq:method_online_risk}\;
}
Sort each group stably by increasing $\rho_{q,t}$ and
concatenate $\mathcal{G}_M,\mathcal{G}_{M-1},\cdots,\mathcal{G}_1$ to
obtain $\sigma_t$\;
Initialize $\boldsymbol{\beta}_t^{(0)}\leftarrow
\boldsymbol{\beta}_{t-1}$\;
\For{$s=0$ \KwTo $K-1$}{
Compute $\boldsymbol{\kappa}_t^{(s)}\leftarrow
\boldsymbol{\kappa}\odot\boldsymbol{\beta}_t^{(s)}$\;
Apply the ordered projections in \eqref{eq:method_online_projection}
and propagate the predicted trajectory using
\eqref{eq:method_online_prediction}\;
Evaluate the online objective $\mathcal{L}_{{\rm on},t}$ via
\eqref{eq:method_online_objective}\;
Update $\boldsymbol{\beta}_t^{(s+1)}$ via
\eqref{eq:method_online_update}\;
}
Set $\boldsymbol{\beta}_t\leftarrow\boldsymbol{\beta}_t^{(K)}$ and
compute $\boldsymbol{\kappa}_t\leftarrow
\boldsymbol{\kappa}\odot\boldsymbol{\beta}_t$\;
Recompute the projections with input clipping via
\eqref{eq:method_online_projection} using $\sigma_t$ and $\boldsymbol{\kappa}_t$\;
Obtain $\mathbf{u}_{{\rm safe},t}$ via
\eqref{eq:method_online_final_control}\;
\Return{$\mathbf{u}_{{\rm safe},t}$, $\boldsymbol{\beta}_t$, $\{\mathbf{z}_{0j,t}\}$}
\end{algorithm}

To examine how the projection order affects constraint
satisfaction, consider the final pass at a fixed sampling instant
with the gains and affine constraints held constant. Reindex the
constraints according to $\sigma_t$ and omit the time index.
Let $m_i(\mathbf u)=\mathbf A_i\mathbf u-c_i$ and
$\mathbf u^{(i)}=\widetilde{\mathbf u}_t^{(i)}$. Then \eqref{eq:method_online_projection} becomes
\begin{equation}
    \mathbf v^{(i)} = \mathbf u^{(i-1)}+\lambda_i\mathbf A_i^\top,\quad \mathbf u^{(i)} = \operatorname{Proj}_U(\mathbf v^{(i)}) = \mathbf v^{(i)}+\mathbf d_i,
    \label{eq:method_projection_increment}
\end{equation}
where $\mathbf d_i$ denotes the correction due to input saturation.
For $\|\mathbf A_i\|_2^2\geq\tau$,
$\lambda_i=[-m_i(\mathbf u^{(i-1)})]_+/\|\mathbf A_i\|_2^2$.
Otherwise, $\lambda_i=0$.

\begin{myTheo}[Constraint violation after sequential projection]
\label{thm:projection_bound}
For each $i$ with $\|\mathbf A_i\|_2^2\geq\tau$, the violation
of the $i$-th affine constraint after one pass is bounded by
\begin{equation}
    \big[-m_i(\mathbf u^{(N)})\big]_+ \leq \sum_{j=i+1}^{N}\lambda_j [-\mathbf A_i\mathbf A_j^\top]_+ +\sum_{j=i}^{N}[-\mathbf A_i\mathbf d_j]_+ .
    \label{eq:method_projection_bound}
\end{equation}
\end{myTheo}
\begin{IEEEproof}
By \eqref{eq:pre_projection_closed}, $m_i(\mathbf v^{(i)})\geq0$.
Summing \eqref{eq:method_projection_increment} gives
\begin{equation}
    m_i(\mathbf u^{(N)}) = m_i(\mathbf v^{(i)}) +\sum_{j=i+1}^{N}\lambda_j\mathbf A_i\mathbf A_j^\top +\sum_{j=i}^{N}\mathbf A_i\mathbf d_j ,
    \label{eq:method_projection_identity}
\end{equation}
which yields \eqref{eq:method_projection_bound} since
$\lambda_j\geq0$ and $[a+b]_+\leq[a]_++[b]_+$.
\end{IEEEproof}

\begin{myCorollary}
\label{cor:compatible_projections}
Under the conditions of Theorem~\ref{thm:projection_bound}, if
$\mathbf d_j=\mathbf0$ for $j\geq i$ and
$\mathbf A_i\mathbf A_j^\top\geq0$ for $j>i$, the $i$-th constraint
remains satisfied. If the conditions hold for every $i$, all
affine constraints are satisfied after one pass.
\end{myCorollary}

\begin{myCorollary}
\label{cor:terminal_satisfaction}
For $\|\mathbf A_N\|_2^2\geq\tau$, the violation of the last
constraint is bounded by $[-\mathbf A_N\mathbf d_N]_+$.
Thus, the last constraint holds if clipping leaves the final projection unchanged.
\end{myCorollary}

\begin{remark}\label{rem:singlepass}
For each projected affine constraint, the two sums in
\eqref{eq:method_projection_bound} bound the contributions of
subsequent projections and input saturation, respectively.
Of the $N-i$ subsequent projections, only those with
$\mathbf A_i\mathbf A_j^\top<0$ can reduce $m_i$ before saturation.
This motivates placing higher-risk constraints later within each
group to limit the number of potential conflicts. For $i=N$, only the final saturation term
remains. Fewer terms need not yield a tighter bound, since
$\lambda_j$ and $\mathbf d_j$ depend on the order.
If projection $i$ is skipped, the bound requires the additional
term $[-m_i(\mathbf u^{(i-1)})]_+$.
\end{remark}

\begin{table*}[!t]
  \centering
  \caption{Navigation performance on the development maps under three intrusion levels}
  \label{tab:main_ood}
  \footnotesize
  \setlength{\tabcolsep}{4.65pt}
  \renewcommand{\arraystretch}{1.145}
  \begin{tabularx}{\textwidth}{cl*{7}{>{\centering\arraybackslash}X}}
    \toprule
    \textbf{Intrusion} & \textbf{Method} & \textbf{GR} (\%)\,$\uparrow$ & \textbf{CFR} (\%)\,$\uparrow$ &
    \textbf{CFSR} (\%)\,$\uparrow$ & \textbf{CL} (m)\,$\uparrow$ &
    \textbf{LVR} (\%)\,$\downarrow$ & \textbf{SVR} (\%)\,$\downarrow$ & \textbf{RT} (s)\,$\downarrow$ \\
    \midrule
    \multirow{8}{*}{\textit{Light}} & Nominal & 100.0 & \phantom{0}40.0 & \phantom{0}40.0 & \mbox{\llap{$-$}0.090} & \phantom{0}8.0 & 100.0 & \phantom{0}6.13 \\
     & HOCBF & \phantom{0}46.0 & \phantom{0}82.0 & \phantom{0}31.0 & 0.118 & 10.0 & \phantom{00}0.0 & \phantom{0}9.26 \\
     & BarrierNet$^{\dagger}$ & \phantom{00}4.0 & \phantom{0}67.0 & \textemdash & 0.042 & 90.0 & \phantom{00}2.0 & \phantom{0}8.26 \\
     & BarrierNet-slack ($10^2$)$^{\dagger}$ & \phantom{0}10.0 & \phantom{0}64.0 & \textemdash & 0.047 & \phantom{0}9.0 & \phantom{0}70.0 & 12.10 \\
     & BarrierNet-slack ($10^3$)$^{\dagger}$ & \phantom{00}1.0 & \phantom{0}77.0 & \textemdash & 0.095 & \phantom{0}8.0 & \phantom{0}63.0 & 17.45 \\
     & PoSafeNet-Mixture$^{\dagger}$ & \phantom{00}0.0 & 100.0 & \phantom{00}0.0 & 0.232 & \phantom{0}8.0 & \phantom{00}0.0 & \textemdash \\
     & PoSafeNet-Hard$^{\dagger}$ & \phantom{00}0.0 & 100.0 & \phantom{00}0.0 & 0.250 & \phantom{0}8.0 & \phantom{00}0.0 & \textemdash \\
    \rowcolor{apsrow}\cellcolor{white} & \textbf{APSNet} & 100.0 & 100.0 & \textbf{100.0} & 0.170 & 12.0 & \phantom{00}3.0 & \phantom{0}9.83 \\
    \midrule[0.45pt]
    \multirow{8}{*}{\textit{Medium}} & Nominal & 100.0 & \phantom{0}40.0 & \phantom{0}40.0 & \mbox{\llap{$-$}0.090} & \phantom{0}8.0 & 100.0 & \phantom{0}6.13 \\
     & HOCBF & \phantom{0}33.0 & \phantom{0}75.0 & \phantom{0}19.0 & 0.101 & 17.0 & \phantom{00}0.0 & \phantom{0}9.89 \\
     & BarrierNet$^{\dagger}$ & \phantom{00}1.0 & \phantom{0}64.0 & \textemdash & 0.024 & 90.0 & \phantom{00}9.0 & \phantom{0}7.90 \\
     & BarrierNet-slack ($10^2$)$^{\dagger}$ & \phantom{00}3.0 & \phantom{0}63.0 & \textemdash & 0.011 & 12.0 & \phantom{0}69.0 & 12.47 \\
     & BarrierNet-slack ($10^3$)$^{\dagger}$ & \phantom{00}0.0 & \phantom{0}73.0 & \phantom{00}0.0 & 0.060 & \phantom{0}8.0 & \phantom{0}63.0 & \textemdash \\
     & PoSafeNet-Mixture$^{\dagger}$ & \phantom{00}0.0 & 100.0 & \phantom{00}0.0 & 0.225 & \phantom{0}8.0 & \phantom{00}0.0 & \textemdash \\
     & PoSafeNet-Hard$^{\dagger}$ & \phantom{00}0.0 & 100.0 & \phantom{00}0.0 & 0.244 & \phantom{0}8.0 & \phantom{00}0.0 & \textemdash \\
    \rowcolor{apsrow}\cellcolor{white} & \textbf{APSNet} & 100.0 & 100.0 & \textbf{100.0} & 0.137 & 13.0 & \phantom{00}8.0 & 10.15 \\
    \midrule[0.45pt]
    \multirow{8}{*}{\textit{Heavy}} & Nominal & 100.0 & \phantom{0}40.0 & \phantom{0}40.0 & \mbox{\llap{$-$}0.090} & \phantom{0}8.0 & 100.0 & \phantom{0}6.13 \\
     & HOCBF & \phantom{0}15.0 & \phantom{0}74.0 & \phantom{00}7.0 & 0.094 & 24.0 & \phantom{00}0.0 & 10.51 \\
     & BarrierNet$^{\dagger}$ & \phantom{00}0.0 & \phantom{0}64.0 & \phantom{00}0.0 & 0.016 & 90.0 & \phantom{0}13.0 & \textemdash \\
     & BarrierNet-slack ($10^2$)$^{\dagger}$ & \phantom{00}1.0 & \phantom{0}63.0 & \textemdash & 0.001 & 23.0 & \phantom{0}68.0 & 10.40 \\
     & BarrierNet-slack ($10^3$)$^{\dagger}$ & \phantom{00}0.0 & \phantom{0}71.0 & \phantom{00}0.0 & 0.043 & \phantom{0}8.0 & \phantom{0}63.0 & \textemdash \\
     & PoSafeNet-Mixture$^{\dagger}$ & \phantom{00}0.0 & 100.0 & \phantom{00}0.0 & 0.224 & \phantom{0}8.0 & \phantom{00}0.0 & \textemdash \\
     & PoSafeNet-Hard$^{\dagger}$ & \phantom{00}0.0 & 100.0 & \phantom{00}0.0 & 0.238 & \phantom{0}8.0 & \phantom{00}0.0 & \textemdash \\
    \rowcolor{apsrow}\cellcolor{white} & \textbf{APSNet} & 100.0 & \phantom{0}99.0 & \phantom{0}\textbf{99.0} & 0.110 & 13.0 & \phantom{0}10.0 & 10.60 \\
    \bottomrule
  \end{tabularx}
  \par\vspace{2pt}
  \begin{minipage}{\textwidth}
    \footnotesize
    Each level comprises the same 100 maps. A dash denotes an unavailable CFSR or an undefined RT. A zero GR implies a zero CFSR.\\
    $^{\dagger}$Only aggregate results were available for the marked methods.
  \end{minipage}
\end{table*}

\section{Experiments} \label{sec:experiments}

The navigation experiments examine how the order of projection and the adaptation of the HOCBF gains affect collision avoidance, goal reaching, and compliance with lane and speed constraints. The two mechanisms are evaluated separately on paired episodes. We further investigate how APSNet modifies the motion of a robotic manipulator during object transport in the presence of static and moving obstacles.

\subsection{Multi-Constraint Robot Navigation}
\label{subsec:multi_constraint_navigation}

\subsubsection{Experimental Setup and Evaluation Metrics}

The mobile robot is modeled as a dynamically extended unicycle with state $\mathbf{x}=(p_x,p_y,\theta,v)$ and input $\mathbf{u}=(\omega,a)$. Here, $(p_x,p_y)$ denotes the rear-axle position, $\theta$ is the heading, and $v$ is the forward speed. With angular velocity $\omega$ and longitudinal acceleration $a$, the continuous-time dynamics are given by
\begin{equation} \begin{bmatrix} \dot{p}_x\\ \dot{p}_y\\ \dot{\theta}\\ \dot{v} \end{bmatrix} = \begin{bmatrix} v\cos\theta\\ v\sin\theta\\ 0\\ 0 \end{bmatrix} + \begin{bmatrix} 0 & 0\\ 0 & 0\\ 1 & 0\\ 0 & 1 \end{bmatrix} \begin{bmatrix} \omega\\ a \end{bmatrix}. \label{eq:exp_unicycle_dynamics} \end{equation}

The initial state of the robot is randomly sampled in an environment with convex polygonal obstacles. The nominal controller steers the robot toward the goal $\mathbf{p}_g=(7,0)$ without accounting for obstacles, lane boundaries, or the comfort-speed limit. The base gains of APSNet were learned from $184$ nominal trajectories ($22{,}284$ samples) generated with seed $7$. Starting from $(2.6,2.6)$, the gains were calibrated to $(2.210,1.853)$ using Adam for $20$ epochs with $\lambda_s=2$, a batch size of $128$, and a learning rate of $10^{-3}$.

\begin{figure}[!htbp]
    \centering
    \includegraphics[width=\columnwidth]{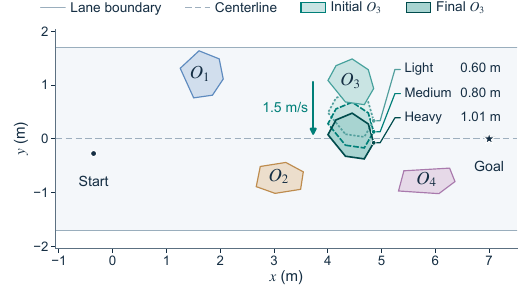}
    \caption{Representative navigation map. The three outlines show the final positions of $O_3$ under light, medium, and heavy intrusion.}
    \label{fig:ood_benchmark}
\end{figure}

Obstacle $O_3$ moved laterally at $1.5$~m/s (Fig.~\ref{fig:ood_benchmark}). On each map, the initial state was held fixed across light, medium, and heavy intrusion. The corresponding mean intrusion depths over the $100$ development maps were $0.499$, $0.669$, and $0.839$~m, respectively. The onset times were adjusted so that all three motions ended at the same time on a given map. Obstacle positions and sizes, comfort-speed limits, and initial states varied across maps, whereas the lane boundaries were fixed at $y=\pm1.70$~m. An episode ended when the rear axle came within $0.16$~m of the goal or after $39$~s.

The $100$ maps in Tables~\ref{tab:main_ood} and~\ref{tab:ablation} were among those used to select the gain parameters. The selected settings were then evaluated on $800$ held-out maps under the same protocol. Each map yielded three episodes, one per intrusion level, paired across methods. The goal-reaching rate (GR) and collision-free rate (CFR) measure the fractions of episodes in which the robot reached the goal and avoided collisions, respectively. The collision-free success rate (CFSR) requires both outcomes. Reaching time (RT) is averaged over arrivals.

Clearance (CL) is the mean of the minimum signed separations recorded in individual episodes. The separation between the vehicle rectangle and obstacle polygons is computed using the separating axis theorem (SAT), with negative values indicating overlap. The lane- and speed-violation rates (LVR and SVR) are the percentages of episodes in which the vehicle ellipse crossed a lane boundary or the robot exceeded the comfort-speed limit, respectively. Violations present at the initial state are included.

\subsubsection{Controller Design}
The HOCBF controller and all APSNet variants use the same nominal controller. The HOCBF controller solves a single quadratic program with gains $(2,2)$. For a relative-degree-two barrier $h_j$, the auxiliary functions are defined as
\begin{align}
    \psi_{j,0}(\mathbf{x})& =h_j(\mathbf{x}),\\
    \psi_{j,1}(\mathbf{x})& =\dot{h}_j(\mathbf{x})+\kappa_{j,1}h_j(\mathbf{x}),
    \label{eq:exp_hocbf_auxiliary}
\end{align}
which yield the HOCBF condition
\begin{equation}
    \dot{\psi}_{j,1}(\mathbf{x},\mathbf{u})+\kappa_{j,2}\psi_{j,1}(\mathbf{x})\ge 0,
    \label{eq:exp_hocbf_constraint}
\end{equation}
where $\kappa_{j,1}$ and $\kappa_{j,2}$ are positive HOCBF gains. The
comfort-speed constraint has relative degree one and is enforced by
\begin{equation}
    L_f h_v(\mathbf{x})+L_g h_v(\mathbf{x})\mathbf{u}+\kappa_v h_v(\mathbf{x})\ge 0,
    \label{eq:exp_speed_cbf_constraint}
\end{equation}
where $\kappa_v$ denotes the gain for the speed constraint.

HOCBF, BarrierNet, and PoSafeNet represent obstacles by circles. The corresponding barrier function is given by
\begin{equation}
    h_{o,j}^{\rm cir}(\mathbf{x})
    =
    \|\mathbf{p}_c(\mathbf{x})-\mathbf{o}_j\|_2^2
    -
    R_j^2,
    \label{eq:exp_circular_obstacle_barrier}
\end{equation}
where $\mathbf{p}_c(\mathbf{x})$ is the vehicle reference center, $\mathbf{o}_j$ is the center of obstacle $j$, and $R_j$ denotes the effective obstacle radius. The lane and comfort-speed barriers are given by
\begin{equation}
    \left\{
    \begin{aligned}
    h_{\ell}^{-}(\mathbf{x})&=y_c(\mathbf{x})-y_{\min},\\
    h_{\ell}^{+}(\mathbf{x})&=y_{\max}-y_c(\mathbf{x}),\\
    h_v(\mathbf{x})&=v_{\max}-v,
    \end{aligned}
    \right.
    \label{eq:exp_lane_speed_barriers}
\end{equation}
where $y_c$ denotes the lateral position. BarrierNet projects the neural policy output onto the HOCBF constraints in a single optimization~\cite{xiao2023barriernet}, and BarrierNet-slack introduces slack variables. PoSafeNet uses learned weights to combine the outputs of projection heads associated with different obstacle orders~\cite{wong2026posafenet}.

\begin{figure}[!htbp]
\centering
\includegraphics[width=\columnwidth]{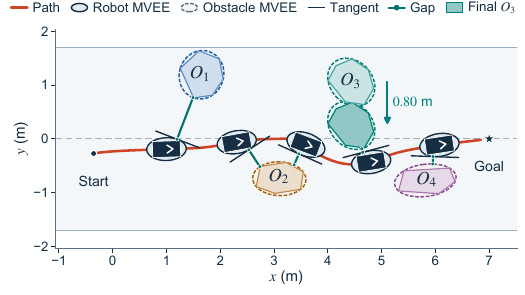}
\caption{MVEE tangents and gaps to the nearest obstacle at five robot poses. The arrow shows the medium intrusion of $O_3$.}
\label{fig}
\end{figure}

\begin{figure*}[t]
  \centering
  \includegraphics[width=\textwidth]{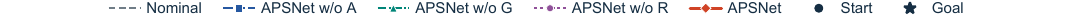}\par
  \begin{subfigure}[b]{0.325\textwidth}
    \centering
    \includegraphics[width=\linewidth]{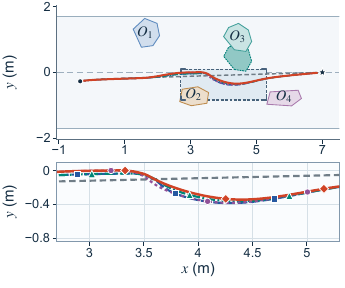}
    \caption{Light intrusion.}
    \label{fig:intrusion_traj_light}
  \end{subfigure}\hfill
  \begin{subfigure}[b]{0.325\textwidth}
    \centering
    \includegraphics[width=\linewidth]{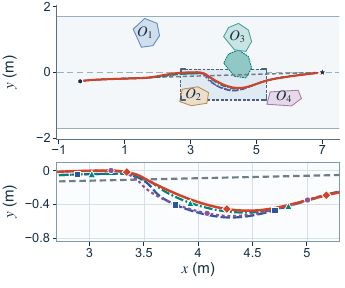}
    \caption{Medium intrusion.}
    \label{fig:intrusion_traj_medium}
  \end{subfigure}\hfill
  \begin{subfigure}[b]{0.325\textwidth}
    \centering
    \includegraphics[width=\linewidth]{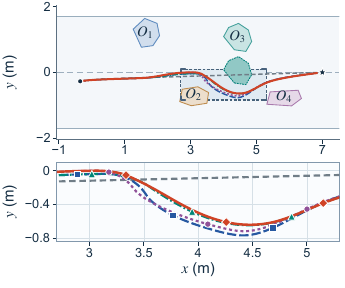}
    \caption{Heavy intrusion.}
    \label{fig:intrusion_traj_heavy}
  \end{subfigure}
  \caption{Paired trajectories of the nominal controller and the four variants in Table~\ref{tab:ablation}. The boxed regions are enlarged below. The darker polygon marks the final position of $O_3$. Collisions are evaluated at the instantaneous obstacle position.}
  \label{fig:intrusion_trajectory_comparison}
\end{figure*}

\begin{figure*}[t]
  \centering
  \begin{subfigure}[b]{0.325\textwidth}
    \centering
    \includegraphics[width=\linewidth]{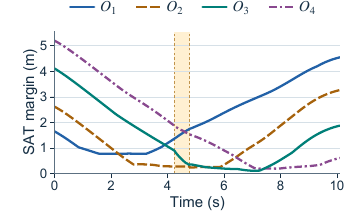}
    \caption{Obstacle SAT margins.}
    \label{fig:apsnet_margins}
  \end{subfigure}\hfill
  \begin{subfigure}[b]{0.325\textwidth}
    \centering
    \includegraphics[width=\linewidth]{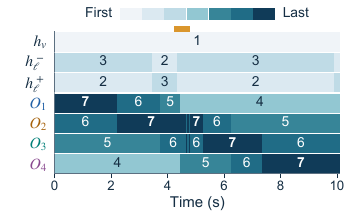}
    \caption{Dynamic projection order.}
    \label{fig:apsnet_order}
  \end{subfigure}\hfill
  \begin{subfigure}[b]{0.325\textwidth}
    \centering
    \includegraphics[width=\linewidth]{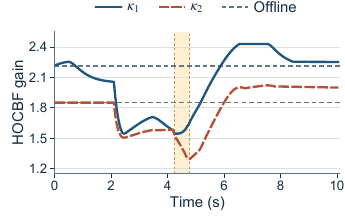}
    \caption{Adaptive HOCBF gains.}
    \label{fig:apsnet_gain}
  \end{subfigure}
  \caption{Online behavior of APSNet under medium intrusion on the map in
  Fig.~\ref{fig:intrusion_trajectory_comparison}. The motion of $O_3$ is marked by shading in (a) and (c) and an orange bar in (b). In (b), ranks 1 and 7 denote the first and last projections, respectively.}
  \label{fig:apsnet_online_priority}
\end{figure*}
For APSNet, the lateral position $y_c$ is evaluated at the ellipse center, and the lateral half-width of the rotated ellipse is subtracted from both lane margins. The resulting margins depend on the heading and are treated in the same way as the obstacle margins. As illustrated in Fig.~\ref{fig}, $\mathbf{z}_{0j}$ determines a supporting hyperplane tangent to the robot MVEE, and $h_{0j}$ measures the signed separation from the hyperplane to the obstacle MVEE. The offset between each obstacle reference point and its MVEE center is retained during translation. Given the hierarchy $\mathcal{G}_{\rm obs} \succ \mathcal{G}_{\rm lane} \succ \mathcal{G}_{\rm speed}$, the speed constraint is processed first, followed by the lane and obstacle constraints. Within each group, projections follow increasing risk in~\eqref{eq:method_online_risk}. For the obstacle projected last, only the saturation term remains in~\eqref{eq:method_projection_bound} under the conditions of Theorem~\ref{thm:projection_bound}.

At each step ($\Delta t=0.05$~s), $F_{\Delta t}$ updates the position using the new heading and speed. The angular velocity and acceleration are bounded by $\pm8$~rad/s and $\pm12$~m/s$^2$, respectively. Three support-direction updates with $\gamma_z=0.18$ are followed by four with $\gamma_z=0.15$. The direction yielding the largest margin in each block is retained, and the final direction is held fixed during prediction. The perturbation in~\eqref{eq:method_mvee_halfspace_terms} is $\delta=10^{-4}$. All APSNet variants extrapolate obstacle positions one and two steps ahead at constant velocity. The velocity estimate is initialized to zero and subsequently computed from the two most recent noise-free observations. The controller has no access to future obstacle positions.
For online gain adaptation, $H=1$, $K=4$, and $\eta=0.005$. The multipliers are initialized to $\mathbf{1}_2$ at the beginning of each episode and constrained to $[0.7,1.1]$. The buffer and weights in~\eqref{eq:method_online_objective} are set to $\varepsilon_b=0.08$ and $(\lambda_b,\lambda_u,\lambda_\beta)=(750,0.10,0.04)$, respectively.

\subsubsection{Results and Discussion}

Table~\ref{tab:main_ood} illustrates why both goal reaching and collision avoidance need to be considered. The nominal controller reached the goal in every episode, but only $40\%$ of the arrivals were collision-free. Conversely, both PoSafeNet variants avoided collisions in all episodes without reaching the goal. For HOCBF, the CFR remained above $70\%$ at all three levels, whereas the CFSR decreased from $31\%$ to $7\%$ as the intrusion depth increased. APSNet reached the goal in all $300$ episodes, with one collision under heavy intrusion. Its CL decreased from $0.170$ to $0.110$~m. At each level, eight initial states violated a lane boundary. Of the remaining $92$ episodes, $4$, $5$, and $5$ involved lane violations under light, medium, and heavy intrusion, respectively. Differences in obstacle representations and nominal policies limit direct comparisons among the controllers. Both factors were held fixed in the ablation study.

\subsubsection{Ablation Study}
The four variants in Table~\ref{tab:ablation} shared the same nominal controller, MVEEs, base gains, and input bounds over all $300$ episodes. In \mbox{APSNet w/o R}, the speed constraint was followed by the lower and upper lane constraints and then by obstacles $O_1$ through $O_4$ in a fixed order. \mbox{APSNet w/o G} retained the offline gains, and \mbox{APSNet w/o A} fixed both the order and the gains. The joint success rate (JSR) is the percentage of episodes ending in collision-free arrival without lane or speed violations. The affine constraint satisfaction rate (ASR) measures the percentage of steps satisfying all seven affine constraints after clipping within a tolerance of $10^{-6}$.

\begin{table}[!htbp]
  \centering
  \caption{Ablation study on the development maps}
  \label{tab:ablation}
  \footnotesize
  \renewcommand{\arraystretch}{1.18}
  \setlength{\tabcolsep}{1.35pt}
  \begin{tabular*}{\columnwidth}{@{\extracolsep{\fill}}lccccccc@{}}
    \toprule
    \textbf{Variant} & \textbf{CFSR}$\uparrow$ & \textbf{CL}$\uparrow$ & \textbf{LVR}$\downarrow$ & \textbf{SVR}$\downarrow$ & \textbf{JSR}$\uparrow$ & \textbf{ASR}$\uparrow$ & \textbf{RT}$\downarrow$ \\
    \midrule
    \mbox{APSNet w/o A} & 95.0 & 0.125 & 17.7 & 28.0 & 58.3 & 87.0 & 10.40 \\
    \mbox{APSNet w/o G} & \bestval{99.7} & \bestval{0.140} & \secondval{14.7} & \secondval{18.3} & \secondval{70.3} & \secondval{87.7} & 10.36 \\
    \mbox{APSNet w/o R} & \secondval{96.7} & 0.128 & 15.0 & 21.0 & 65.7 & 87.0 & \secondval{10.27} \\
    \textbf{APSNet} & \bestval{99.7} & \secondval{0.139} & \bestval{12.7} & \bestval{7.0} & \bestval{81.7} & \bestval{88.1} & \bestval{10.19} \\
    \bottomrule
  \end{tabular*}
  \par\vspace{2pt}
  \scriptsize Rates are in percent, CL in meters, and RT in seconds. Bold and underlined entries indicate the best and second-best distinct values, respectively. Differences were computed before rounding.
\end{table}

With fixed gains, risk-based ordering increased the number of collision-free arrivals from $285$ to $299$. With adaptive gains, the corresponding increase was from $290$ to $299$. CL increased by $0.015$ and $0.011$~m, respectively. Although APSNet and \mbox{APSNet w/o G} achieved the same CFSR, APSNet retained all $211$ joint successes of \mbox{APSNet w/o G} and achieved joint success in $34$ additional episodes. The mean RT also decreased by $0.16$~s. Hence, the benefit of gain adaptation was more apparent when lane and speed violations were considered together with collision-free arrival.
The distinction between task completion and satisfaction of the affine constraints becomes apparent when individual control steps are examined. Of the $61{,}169$ control steps taken by APSNet, at least one affine constraint was violated at $7{,}273$ steps. At $6{,}301$ of these steps, the half-spaces and the admissible input set had a nonempty intersection. Thus, a jointly feasible input existed at most steps with violations. As discussed in Remark~\ref{rem:singlepass}, a single pass need not recover such an input.

\begin{figure}[!htbp]
  \centering
  \includegraphics[width=\columnwidth]{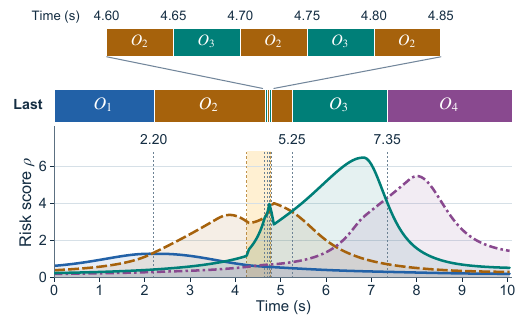}
  \caption{Obstacle risk scores under medium intrusion. The color strip identifies the obstacle projected last. At $5.25$~s, the last projection switches from $O_2$ to $O_3$. The inset enlarges the switches between $O_2$ and $O_3$ near the end of the shaded intrusion interval.}
  \label{fig:apsnet_risk}
\end{figure}

Fig.~\ref{fig:intrusion_trajectory_comparison} shows the trajectories obtained on the same map under the three intrusion levels. Under medium intrusion, risk-based ordering increased the minimum SAT margin from $0.093$ to $0.135$~m with fixed gains. For APSNet, the last projection alternated between $O_2$ and $O_3$ from $4.65$ to $4.80$~s, as shown in Figs.~\ref{fig:apsnet_online_priority}(b) and~\ref{fig:apsnet_risk}. At $5.25$~s, the current MVEE margin of $O_2$ was smaller than that of $O_3$ ($0.194$ versus $0.209$~m). Two steps ahead under zero input, the predicted margins were $0.200$ and $0.198$~m, respectively. The order was therefore reversed, and $O_3$ received the higher risk score in~\eqref{eq:method_online_risk}. Its constraint was projected last until $O_4$ took its place at $7.35$~s. Over the $615$ steps on the map in Fig.~\ref{fig:intrusion_trajectory_comparison} across all three levels, the median, 95th-percentile, and maximum CPU times were $7.68$, $9.35$, and $14.05$~ms, respectively, using single-threaded PyTorch~2.2.2. All were below the $50$~ms sampling period.

\begin{figure*}[!t]
  \centering
  % The source strips include decorative frames. Only the surrounding
  % bands are clipped. Timestamps are typeset below the original frames.
  \begin{subfigure}[b]{\textwidth}
    \centering
    \includegraphics[width=\linewidth,trim=7.5bp 22bp 6.5bp 10.5bp,clip]{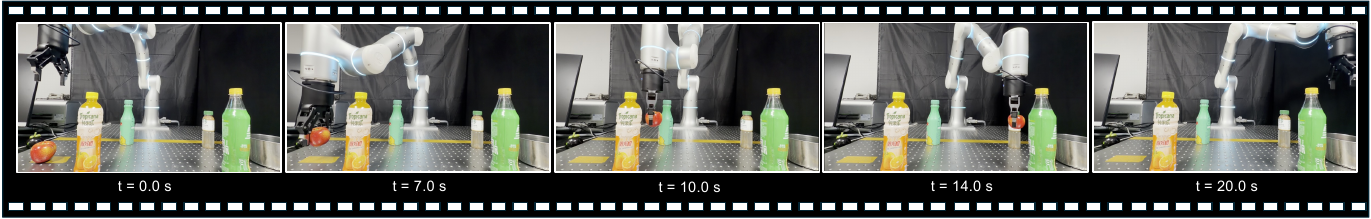}\par
    \footnotesize
    \makebox[.2\linewidth]{$t=0.0$~s}\makebox[.2\linewidth]{$t=7.0$~s}\makebox[.2\linewidth]{$t=10.0$~s}\makebox[.2\linewidth]{$t=14.0$~s}\makebox[.2\linewidth]{$t=20.0$~s}\par
    \caption{Static obstacles.}\label{fig:realworld_static}
  \end{subfigure}\par\smallskip
  \begin{subfigure}[b]{\textwidth}
    \centering
    \includegraphics[width=\linewidth,trim=6.4bp 22.5bp 6.3bp 11.8bp,clip]{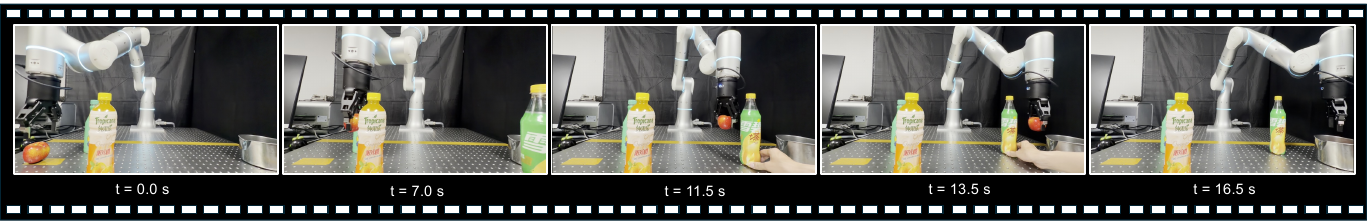}\par
    \footnotesize
    \makebox[.2\linewidth]{$t=0.0$~s}\makebox[.2\linewidth]{$t=7.0$~s}\makebox[.2\linewidth]{$t=11.5$~s}\makebox[.2\linewidth]{$t=13.5$~s}\makebox[.2\linewidth]{$t=16.5$~s}\par
    \caption{Static and moving obstacles.}\label{fig:realworld_dynamic}
  \end{subfigure}
  \caption{Object transport by the robotic manipulator using APSNet.}
  \label{fig:realworld_experiment}
\end{figure*}

\subsubsection{Evaluation on Held-Out Maps}
For the $2{,}400$ held-out episodes, confidence intervals (CIs) were computed from $10{,}000$ paired bootstrap samples of the $800$ maps. Resampling each map with all methods and intrusion levels preserved the pairing. The primary comparison was the difference in JSR between APSNet and \mbox{APSNet w/o G}. Other intervals were pointwise, without adjustment for multiple comparisons. With fixed gains, risk-based ordering increased the number of collision-free arrivals from $2{,}231$ to $2{,}395$. With adaptive gains, the number increased from $2{,}290$ to $2{,}396$. The respective increases in CFSR were $6.83$ and $4.42$ percentage points ($95\%$ CIs $[5.46,8.25]$ and $[3.42,5.46]$).

\begin{table}[!htbp]
  \centering
  \caption{Gain adaptation on held-out maps}
  \label{tab:gain_holdout}
  \footnotesize
  \renewcommand{\arraystretch}{1.15}
  \setlength{\tabcolsep}{1.75pt}
  \begin{tabular*}{\columnwidth}{@{\extracolsep{\fill}}lccccc@{}}
    \toprule
    \textbf{Gain setting} & \textbf{CFSR}$\uparrow$ & \textbf{LVR}$\downarrow$ & \textbf{SVR}$\downarrow$ & \textbf{JSR}$\uparrow$ & \textbf{RT}$\downarrow$ \\
    \midrule
    Fixed (w/o G) & \secondval{99.79} & 15.38 & 14.46 & 75.96 & 10.204 \\
    Fixed mean & 99.63 & 14.79 & 13.04 & 77.29 & 10.256 \\
    Every five steps & 99.75 & \secondval{12.58} & \secondval{9.79} & \secondval{80.71} & 10.177 \\
    Alternate tuning & \secondval{99.79} & 17.29 & 21.83 & 69.04 & \bestval{9.745} \\
    \textbf{Every step (APSNet)} & \bestval{99.83} & \bestval{11.17} & \bestval{5.67} & \bestval{84.71} & \secondval{10.091} \\
    \bottomrule
  \end{tabular*}
  \par\vspace{2pt}
  \scriptsize All settings use risk-based ordering. Rates are in percent and RT is in seconds. Each row covers $2{,}400$ episodes on the same $800$ maps.
\end{table}

To isolate the effect of gain adaptation, we used risk-based ordering in all settings in Table~\ref{tab:gain_holdout}. Relative to the fixed offline gains, per-step adaptation increased the number of joint successes from $1{,}823$ to $2{,}033$, corresponding to an increase of $8.75$ percentage points in JSR ($95\%$ CI $[7.08,10.46]$). The difference in CFSR was only $0.04$ percentage points ($95\%$ CI $[-0.08,0.21]$). Both the lane- and speed-violation rates decreased, with the larger reduction observed for speed violations. The gain updates therefore had a more pronounced effect on JSR than on CFSR. APSNet recorded three collisions and one timeout. The mean RT decreased by $0.11$~s ($95\%$ CI $[0.08,0.15]$~s). Assigning $39$~s to the timeout still yielded a reduction of $0.10$~s.

We also examined whether a single rescaling of the offline gains or less frequent updates could yield the same improvement. First, the multipliers were fixed at their time-averaged values $(0.981,0.992)$ obtained on $100$ development maps. The JSR was $77.29\%$, or $7.42$ percentage points below that of per-step adaptation ($95\%$ CI $[5.83,9.00]$). Second, the multipliers were updated every five steps and held constant between updates, while the order was recomputed at each step. Updating the gains at every step increased the JSR from $80.71\%$ to $84.71\%$, a gain of $4.00$ percentage points ($95\%$ CI $[3.00,5.04]$). Both schedules used four gradient steps per update. The less frequent schedule required fewer gradient evaluations and was evaluated without retuning.
The adaptation parameters also affected the tradeoff between RT and JSR. With $\varepsilon_b=0.04$, $(\lambda_b,\lambda_u,\lambda_\beta)=(14,0.08,0.04)$, and multiplier bounds of $[0.2,1.5]$, per-step adaptation shortened the mean RT by $0.35$~s relative to the selected setting. However, the JSR decreased from $84.71\%$ to $69.04\%$, with increases in both lane and speed violations.

% \newpage
\subsection{Real-World Robotic Manipulator Experiments}
\label{subsec:realworld}

In this section, we evaluated APSNet in a robotic manipulation task using real-time depth measurements.

\subsubsection{Experimental Platform}

A 7-DOF Flexiv Rizon~4 manipulator with a Flexiv-GN01 gripper grasped an object and transported it to a target region among static and moving obstacles. An Intel RealSense D435 camera in an eye-to-hand configuration provided depth images, which were converted into point clouds in the robot base frame. After workspace cropping, self-filtering, and denoising, the points were clustered to locate the obstacles. Obstacle velocities were estimated by associating the detected positions across successive frames.

To account for the dimensions of the gripper and the object, the horizontal collision envelope at the tool center point (TCP) was modeled as a heading-aligned ellipse with major and minor diameters of $0.15$ and $0.08$~m, respectively. At each control cycle, a nominal velocity controller generated a command based on the current TCP state and the target position. APSNet modified the nominal command according to the observed obstacles, workspace boundaries, and velocity limit. The modified command was converted into a short-horizon Cartesian target approximately $0.02$~m from the current TCP position. The low-level controller tracked the target at $20$~Hz and limited TCP translational speed to $0.10$~m/s.

\subsubsection{Results and Discussion}
\begin{figure}[!htbp]
\centering
\includegraphics[width=0.98\linewidth]{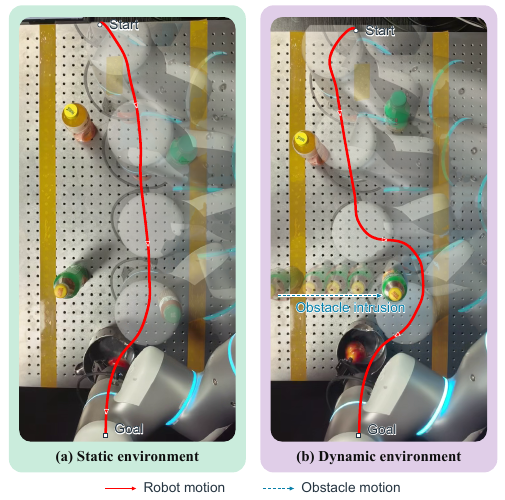}
\caption{Top views of the TCP trajectories. The dashed arrow in (b) indicates the direction of obstacle motion.}
\label{fig:real_robot_top_view}
\end{figure}

Figs.~\ref{fig:realworld_experiment} and~\ref{fig:real_robot_top_view} show the execution sequences and the corresponding trajectories viewed from above. In the static environment, four columnar obstacles were arranged alternately along the direction of transport. As the TCP approached each obstacle, APSNet adjusted the lateral position and heading of the end effector to guide the object through the gap between adjacent obstacles. The end effector was then reoriented toward the goal. The TCP remained within the workspace boundary throughout the task and reached the goal with a final position error of approximately $17.9$~mm.

In the dynamic environment, two obstacles remained fixed and a third moved laterally into the path of the TCP from the right. The moving obstacle traveled approximately $0.281$~m and reached a peak velocity of approximately $0.131$~m/s. Based on the point-cloud observations, APSNet guided the TCP laterally around the obstacle. The TCP reached the target region with a final position error of approximately $17.5$~mm.

\section{Conclusion} \label{sec:conclusion}

In this paper, an adaptive priority safety network has been proposed for safety-critical control with multiple constraints. By predicting safety margins, APSNet assigns later projections to higher-risk constraints within each group while preserving the prescribed group priorities. The derived violation bound explains why later projections are preferred for higher-risk constraints, although a single pass cannot guarantee joint constraint satisfaction. Experiments showed that risk-based ordering improved the collision-free success rate, while online gain adaptation further reduced lane and speed violations. Experiments with a robotic manipulator demonstrated the applicability of APSNet to object transport among static and moving obstacles.

\ifCLASSOPTIONcaptionsoff
  \newpage

\fi

\end{document}